\documentclass[11pt]{article}
\usepackage[a4paper,margin=27mm]{geometry}
\usepackage{lmodern}
\usepackage[nocompress]{cite}
\usepackage{amsmath,amssymb,graphicx,tabularx,array,booktabs,textcomp}
\usepackage[section]{placeins}
\usepackage{etoolbox,float}
\DeclareUnicodeCharacter{00B5}{\ensuremath{\mu}}
\DeclareUnicodeCharacter{03BB}{\ensuremath{\lambda}}
\usepackage[hidelinks]{hyperref}

\hypersetup{pdftitle={InterLat: Editable and Composable Reasoning Workspaces with Dependency-Driven Local Re-execution},pdfauthor={Qun Xu and Wenhao Liu}}
\begin{document}
\begin{center}
{\LARGE\bfseries InterLat: Editable and Composable\\Reasoning Workspaces with Dependency-Driven\\Local Re-execution\par}
\vspace{1.2em}
{\large Qun Xu\qquad Wenhao Liu$^{*}$\par}
\vspace{.5em}
{\small School of Business, Shanghai DianJi University, Shanghai, China\par}
{\small $^{*}$Corresponding author: \href{mailto:wenhaoliu@st.sdju.edu.cn}{wenhaoliu@st.sdju.edu.cn}\par}
\end{center}
\begin{abstract}
Editing a completed reasoning state is hard because a compressed trace has no addressable field: a change forces regeneration or stale values. InterLat represents reasoning as an editable node-level workspace $W=(G,Z)$. A dependency graph binds variable identity and computation order, each node stores an explicit value, and an edit re-executes only the descendants of the edited node. Values come from canonicalized text via a calibrated digit readout; operators are fitted on node truth from 300 graphs. The arithmetic layer is representation-agnostic: Qwen features, raw token embeddings, one-hot digits, and a fixed random vector all answer all 10,800 edits exactly, so the model is not required for arithmetic. On 5,400 branch graphs the edits are exact for three seeds, both edit orders, and 500 twenty-edit trajectories. Local execution pays off after the second cached edit and the fifth uncached GPU edit; private-edit speedup grows from 3.74$\times$ at 20 branches to 8.19$\times$ at 100. On Belief-R a neural instantiation reaches BREU 0.362 (copying: 0.314; rule solver: 0.506); fusion reaches 0.514 without a significant gain. On hotel bills from independent MultiWOZ utterances, with a rule front-end, learned and symbolic workspaces return identical bills and 34/48 trajectories are exact; pairing a Qwen3-1.7B field-extraction front-end with the workspace raises full-trajectory accuracy from 16/48 to 29/48 (McNemar p=0.007) and matches an 8B chain-of-thought baseline (28/48), although single-step accuracy is 158/192 versus 164/192. The symbolic executor is an oracle; the contribution is a representation-agnostic workspace with exact, width-scaling local re-execution.
\par\medskip\noindent\textbf{Keywords:} belief revision, dependency-driven re-execution, editable workspace, instruction parsing, value canonicalization
\end{abstract}
\section{Introduction}

An agent has computed a procurement plan. The workspace holds budget 1000, unit price 120, shipping 40, stock 3, and target 10, which imply a need of 7 units, goods cost 840, total cost 880, remaining budget 120, and feasibility true. The user changes the unit price to 150. A reliable system should update the price, recompute the goods cost (1050), the total cost (1090), the remaining budget (-90), and feasibility (false), while preserving stock, target, and need. If the user next changes the target to 8, the system should combine the second edit with the first, keep the price at 150, and derive a need of 5, a total cost of 790, and a remaining budget of 210. Each step is a local computation on a dependency graph, and the graph does not change when a value changes. Fig.~1 tracks the unit price, units needed, and remaining budget across the two edits.

\begin{figure}[!t]
\centering
\begingroup\makeatletter\ifcsname Gread@transgrouptrue\endcsname\let\Gread@transgrouptrue\Gread@transgroupfalse\fi\makeatother
\includegraphics[width=\linewidth,height=.34\textheight,keepaspectratio]{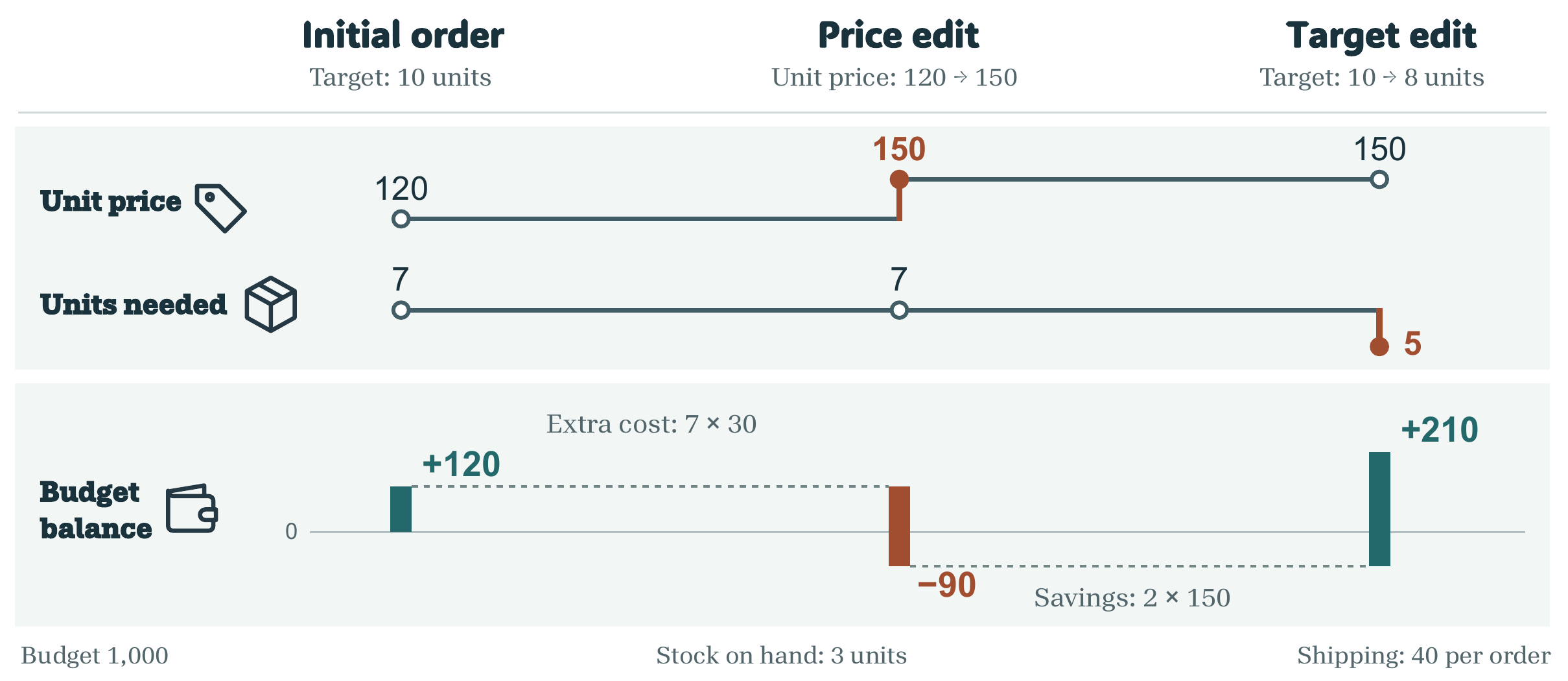}
\endgroup
\caption{Two successive edits to one procurement order. Raising the unit price from 120 to 150 adds 210 to the cost of seven units, moving the budget balance from $+120$ to $-90$. Lowering the target from ten to eight reduces the order by two units at the revised price, saving 300 and bringing the balance to $+210$.}
\end{figure}

Current compressed-reasoning systems do not expose this structure. CODI distills an explicit chain of thought into a short continuous trace \cite{codi2025}; Coconut feeds hidden states back as continuous thoughts \cite{coconut2025}; RiM uses fixed memory blocks \cite{rim2026}; LatentMAS passes a whole latent memory between agents \cite{latentmas2026}; Tyler routes typed latent operators during decoding \cite{tyler2026}. These methods make reasoning compact, but the trace is optimized for one answer: it has no addressable field, no guarantee that unrelated values are preserved, and no mechanism that re-executes only the dependent part of a computation. A condition change therefore forces full regeneration or leaves a state that contradicts the new input.

Our earlier continuous-state instantiation of a node-typed workspace exposed this limit directly. A $2\times256$ continuous node state, executed by a four-layer Transformer, reached only 59.5\% on single-digit multiplication and 33.0\% on a seven-node addition chain, failed multi-digit carry across four architectures (0.5--1.5\%), and produced no wall-clock speedup because the neural reader dominated the edit time. A layer-by-layer probe located the failure: on a four-branch graph the encoder read 1,500/1,500 inputs but the first derived layer answered only 1,033/1,200, the second 226/600, and the root 41/300. The bottleneck was not the graph or the edit operation but the continuous state's inability to carry exact multi-digit values.

The fix is to move the burden from the state to the interface. Each node stores an explicit number; the graph binds a variable identifier to that number; the variable's digits are read through one canonical format; a linear calibrator turns a digit representation into a value; and the coefficients of add, subtract, and multiply are fitted from node truth on 300 mixed-operation graphs. The representation can come from a frozen encoder, from raw token embeddings, from one-hot digits, or from a fixed random vector; all four answer every edit exactly, which decouples the arithmetic layer from the language model. An edit replaces one value and re-executes its descendants in topological order, leaving every other node untouched. The model still supplies the representation, but it no longer has to carry exact multi-digit arithmetic through a continuous vector.

We evaluate four questions. First, can the workspace compute exact arithmetic after an edit across graph widths and value ranges? On 5,400 base tasks with one private and one shared edit each, all three fitting seeds, both edit orders, and 500 twenty-edit trajectories are exact; a Llama encoder and three new data seeds reproduce the result. Second, is re-execution actually cheaper, for edits and for queries? Private edits are 1.61$\times$, 2.01$\times$, and 2.74$\times$ faster than full rebuild at 5, 7, and 12 branches, and reading three queries from one workspace is 2.80$\times$ faster than rebuilding per query. Third, does the edit semantics transfer to language tasks? A neural instantiation on Belief-R reaches BREU 0.362 versus 0.314 for copying its initial answer and 0.506 for a structured rule solver, and answers more update cases than the rule solver (110/509 versus 45/509), while a structured parser on 600 procurement change instructions selects the correct supplier in 600/600 versus 396/600 for Qwen3-1.7B. Fourth, can the system find the field to change in independent human language? On MultiWOZ hotel bills the learned and symbolic workspaces return identical bills and 34 of 48 trajectories are exact at every step. Pairing a Qwen3-1.7B field-extraction front-end with the workspace raises full-trajectory accuracy from 16/48 for 1.7B 4-shot chain-of-thought to 29/48 (McNemar p=0.007) and matches a Qwen3-8B chain-of-thought baseline (28/48), although single-step accuracy is lower (158/192 versus 164/192); residual errors come from field identification.

Our contributions are four.

1. \textbf{An editable node-level workspace with exact local re-execution.} A dependency graph records variable identity and computation order, each node stores an explicit value, and an edit re-executes only the descendants of the edited node. Local re-execution and full rebuild agree on 10,800/10,800 edits, under both edit orders, across 500 twenty-edit trajectories, and on 641/641 belief-revision pairs; unaffected nodes are preserved in every case. The workspace replaces a continuous state that failed exact multi-digit arithmetic: the same items the previous model answered 237/400, 85/400, and 61/400 are answered 400/400. Replacing the encoder with Llama and rerunning on three new data seeds leaves the results at 100\%.

2. \textbf{A representation-agnostic arithmetic layer with fitted operator semantics.} A canonical digit format, a linear place-value calibrator, a learned decimal recursion, and least-squares operator coefficients let the workspace compute add, subtract, and multiply over 0--999 without an end-to-end arithmetic network. The layer does not depend on the encoder: Qwen features, raw token embeddings, one-hot digits, and a fixed random vector all answer 10,800/10,800, so the representation and the execution are decoupled by design (Section~VI-B). The two design choices are supported by a development ablation: canonical digit formatting raises single-digit addition from 720/960 to 960/960, and the product term raises mixed-operation accuracy from 244/960 to 960/960.

3. \textbf{Measured reuse that grows with graph width.} Private edits are 1.61$\times$, 2.01$\times$, and 2.74$\times$ faster than full rebuild at 5, 7, and 12 branches, and the speedup rises to 3.74$\times$, 6.13$\times$, and 8.19$\times$ at 20, 50, and 100 branches as the recomputed share of derived nodes falls from 14.3\% to 4.0\%. On a 5,000-step private-edit sequence the cumulative local route becomes cheaper than repeated rebuild after the second edit with cached features and the fifth with uncached GPU encoding. Reading three queries from one workspace is 2.80$\times$ faster than rebuilding per query; shared edits affect the whole graph and do not speed up.

4. \textbf{Editing beliefs, procurement orders, and hotel bills.} A neural Belief-R instantiation reaches BREU 0.362, improving on its own initial answer by 0.047 (95\% bootstrap interval [0.013, 0.080]) and beating the rule solver on update cases (110/509 versus 45/509) while losing on maintenance (67/132 versus 122/132). A structured parser satisfies 300/300 paired procurement instructions versus 99/300 for Qwen3-1.7B (148/300 with six demonstrations). On hotel bills driven by independent MultiWOZ utterances, the learned and symbolic workspaces return identical bills and 34 of 48 trajectories are exact at every step with the rule front-end. Coupling a Qwen3-1.7B field-extraction front-end with the workspace raises full-trajectory accuracy from 16/48 for 1.7B 4-shot chain-of-thought to 29/48 (McNemar p=0.007; paired difference +27.1 percentage points, 95\% interval +6.25 to +45.83) and matches a 4.7$\times$ larger Qwen3-8B chain-of-thought baseline (28/48; p=1.0), although single-step accuracy is lower (158/192 versus 164/192). The workspace's residual errors come from identifying which field to change.

\section{Related Work}

\subsection{Compressed reasoning and latent working memory}

Explicit chain-of-thought prompting \cite{wei2022cot} and scratchpads \cite{nye2021} expose intermediate steps as text, but the trace grows with depth and must be regenerated when an input changes. CODI trains an explicit chain-of-thought teacher and a continuous student, distilling the teacher's hidden states into a few latent tokens \cite{codi2025}. Coconut replaces reasoning steps with continuous thoughts by feeding the last hidden state back as the next input \cite{coconut2025}. RiM represents a latent workspace as fixed memory blocks \cite{rim2026}; LatentMAS shares a latent working memory across agents through KV concatenation \cite{latentmas2026}; Tyler routes three latent operator types during decoding \cite{tyler2026}. External agent memories such as Generative Agents \cite{park2023generative} and MemGPT \cite{packer2023memgpt} persist textual context across interactions, but retrieve unstructured memories rather than typed dependencies. These methods compress or store a trace for one answer or one context; none exposes a persistent node that can be addressed, edited, and re-executed together with its dependents. InterLat keeps the compactness of a latent trace, and replaces the single trace or memory block with a graph of typed nodes whose values are explicit and whose dependencies are recorded.

\subsection{Program-aided and neuro-symbolic numerical reasoning}

Program-aided methods separate language understanding from exact execution by calling an external interpreter: PAL \cite{gao2023pal} and Program of Thoughts \cite{chen2023pot} generate programs for arithmetic and symbolic tasks, Logic-LM \cite{pan2023logiclm} calls a symbolic solver, and ReAct \cite{yao2023react} and Toolformer \cite{schick2023toolformer} interleave reasoning with tool calls. These systems execute a fresh program or tool call per query; when a user changes one input, the program is regenerated or re-executed from scratch, and no persistent state is exposed for local editing. Neural arithmetic units take the complementary route: NALU \cite{trask2018nalu} and NAU \cite{madsen2020nau} embed arithmetic inductive biases in neural layers to improve extrapolation, but the computation remains a continuous forward pass without addressable intermediate nodes. InterLat shares the goal of decoupling numerical execution from unconstrained continuous vectors, but places canonicalized values and fitted operators inside an editable dependency graph, so an edit re-executes only the affected subgraph.

\subsection{Incremental computation and selective state tracking}

Re-executing only the subgraph affected by a changed input is a classical principle of incremental and self-adjusting computation, from attribute-grammar editors \cite{demers1981,ramalingam1993} and adaptive functional programming \cite{acar2002} to differential dataflow \cite{mcsherry2013}, demand-driven Adapton \cite{hammer2014}, and minimal build systems \cite{mokhov2018}. InterLat adopts this dependency-driven re-execution as the execution layer of a reasoning workspace and isolates graph-update cost from language encoding. Task-oriented dialogue provides a second precedent: MultiWOZ 2.2 \cite{zang2020multiwoz} and trackers such as TRADE \cite{wu2019trade}, SOM-DST \cite{kim2020somdst}, and TripPy \cite{heck2020trippy} maintain structured slot states across turns, and SOM-DST predicts minimal overwrite operations rather than regenerating the full state. These trackers maintain flat key-value beliefs; InterLat couples editable input slots to downstream derived nodes, so updating one field propagates exact updates through dependent calculations while unrelated nodes keep their values.

\subsection{Editing, faithfulness, and belief revision}

Two notions of editing appear in language-model research. Parametric knowledge editing---MEND \cite{mitchell2022}, ROME \cite{meng2022rome}, and MEMIT \cite{meng2023memit}---modifies weights to change stored facts, but MQuAKE \cite{zhong2023mquake} and ripple-effect evaluations \cite{cohen2024ripple} show that weight edits often fail to propagate consistently through multi-hop consequences. InterLat addresses inference-time workspace editing: it changes an ephemeral reasoning state rather than model parameters, and topological re-execution makes multi-hop propagation structural. Our consistency criterion draws on causal abstraction \cite{geiger2025causal}, which formalizes interchange interventions so that changing a high-level variable yields a consistent internal change. Studies of unfaithful chain-of-thought \cite{lyu2023faithful,turpin2023} and shortcut-prone continuous tokens \cite{zhang2026latent} motivate explicit, inspectable node values. Classical belief revision distinguishes updating a state under world change from revising beliefs under new evidence \cite{katsuno1991}, a distinction evaluated for language models by Belief-R \cite{wilie2024belief}; we instantiate the same edit semantics as a structured rule solver and a neural workspace and compare both to same-scale zero-shot baselines.

\subsection{Positioning}

Table 1 compares the closest lines of work; the edit-benchmark column refers to the Belief-R, procurement, and MultiWOZ hotel-bill evaluations, while the arithmetic evaluation is synthetic. CODI and Coconut operate on a single trace; RiM and LatentMAS operate on memory blocks or a whole memory; Tyler selects operators during decoding. InterLat is the only entry with a persistent node-typed graph, an explicit value per node, and an inference-time edit operation that re-executes dependents. It sits at the intersection of incremental re-execution, explicit state tracking, and latent reasoning: incremental computation supplies the update semantics, dialogue state tracking supplies the structured-state precedent, and the language side supplies the text-to-value interface. The table also states the cost of the design: the arithmetic evaluation is synthetic, the neural belief-revision instantiation is not better than the rule solver in aggregate, and the symbolic executor remains an oracle on the arithmetic graphs.

\begin{table}[!t]
\centering
\caption{Feature comparison with the closest reasoning lines.}
\footnotesize\setlength{\tabcolsep}{3pt}
\begin{tabularx}{\linewidth}{l>{\hsize=1.33\hsize\centering\arraybackslash}Xc>{\hsize=0.83\hsize\centering\arraybackslash}Xc>{\hsize=0.95\hsize\centering\arraybackslash}X>{\hsize=0.89\hsize\centering\arraybackslash}X}
\toprule
Method & State & Node-level & Post-hoc edit & Re-execution & Explicit values & Edit benchmark \\ \midrule
CODI & single trace & no & no & no & no & no \\
Coconut & single trace & no & no & no & no & no \\
RiM & memory blocks & block-level & no & no & no & no \\
LatentMAS & latent memory & no & no & no & no & no \\
Tyler & decode-time operators & no & no & no & no & no \\
InterLat & node-typed graph & yes & yes & yes & yes & yes \\ \bottomrule
\end{tabularx}
\end{table}

\section{Problem Formulation}

\subsection{Task graphs and workspace}

A task is a directed acyclic graph G=(V,E) over typed nodes. Each node i has an identifier, a type, an operator $o_{i}$, a parent set Pa(i), and an argument role for each incoming edge. Input nodes carry a value $x_{i}$. A query q designates a set of output nodes $Z_{\mathrm{out}}(q)$. The graph is supplied by the task specification; the workspace does not learn a parser from raw text in the arithmetic experiments.

A workspace is $W=(G,Z)$, where Z=\{$z_{i}$\} is a set of node values. Each node also stores a version. Unlike our earlier instantiation, $z_{i}$ is an explicit numeric value rather than a continuous vector; the learned component is how a variable name and its digits are represented and how operators map input values to output values. Names and dependencies are discrete and are maintained by the graph.

\subsection{Editing and local re-execution}

An edit is a triple $\delta$=(target, op, value) on an input node. The workspace replaces the target value, computes the affected set $\mathrm{Desc}(I)$ of the edited node, and re-executes the affected derived nodes in topological order. Every other node keeps its value and version. The query-restricted set $\mathrm{Desc}(I)$$\cap$$\mathrm{Anc}(q)$ is the design target for lazy execution; the reported implementation re-executes the descendants required for the query.

Consistency is checked by rebuilding the workspace from the edited inputs and comparing answers. C0 is route agreement: the edited route and the rebuild route must give the same answer. C1 is preservation: nodes outside the target and its descendants must keep their value and version. C2 is composition: two independent edits in either order must give the same answer. C3 is re-execution: the number of executed derived nodes and the wall-clock time of an edit against a full rebuild.

\subsection{Learned numeric representation}

The graph associates each input identifier with a digit sequence. A frozen encoder supplies the features, a shared linear readout recovers each digit, and a place recursion assembles the value. Section~IV-B describes the fit.

\section{Method}

\subsection{Node-typed workspace}

The workspace keeps a dictionary from variable identity to value and a dependency graph over variables. Inputs are read once; derived nodes are evaluated in topological order. For a branch graph with w branches, the graph has w private inputs, a set of intermediate nodes, and a shared root. An edit to a private input changes one branch and its descendants; an edit to the shared input changes the whole graph. The implementation stores a value and a version per node and exposes the set of affected nodes for each edit.

\subsection{Learned value representation}

\textbf{Canonical digit format.} The graph stores the variable identifier. For each character of a decimal literal the encoder receives the same role string, \texttt{s = d}, with the character substituted for d. An unseen variable name therefore changes the graph binding while leaving the digit representation unchanged.

\textbf{Linear calibration.} The frozen Qwen encoder and projection produce 256 features per canonical digit string. A shared linear readout is fitted to the ten digit labels by least squares. For a digit string s=d with feature h(s=d), the readout is

\begin{equation}
\hat{d} = w \cdot h(s=d)+b,
\end{equation}

where w and b are fitted on the ten digit labels. The digit value is kept as a real number; rounding is applied only when the queried output node is read.

\textbf{Place recursion.} A multi-digit value is assembled digit by digit. The coefficients of the recursion (how a left digit and a right digit combine into a place value) are fitted on examples spanning 10--39, which fixes decimal place weighting. With left place value $v_L$ and right digit $d_R$, the recursion is

\begin{equation}
\hat{v} = \beta_0 + \beta_1 \hat{v}_L + \beta_2 \hat{d}_R,
\end{equation}

and the fit recovers $(\beta_0,\beta_1,\beta_2)=(0,10,1)$, so $v=10v_L+d_R$. A three-digit value is assembled by two applications of the recursion.

\subsection{Fitted operator semantics}

Each operator has a known identity. For an operator with two inputs, the basis is the constant term, the left input, the right input, and the product of the two inputs. Writing $\ell$ and r for the two inputs and $\phi(\ell,r)=(1,\ell,r,\ell r)$, the fitted operator is

\begin{equation}
\hat{z}_j = \theta_{o_j} \cdot \phi(\ell,r),
\end{equation}

where the coefficient vector $\theta_{o_j}$ is fitted per operator identity by least squares on node truth from 300 mixed-operation graphs, covering addition, subtraction, and multiplication. The product term is what lets a multiplication node be represented: with only linear terms, mixed-operation accuracy stays at 244/960 in development; adding the product term raises it to 960/960 (Section~VI-B). At inference time each node evaluates the fitted polynomial on its parent values. To machine precision, the coefficient vectors are $(0,1,1,0)$ for addition, $(0,1,-1,0)$ for subtraction, and $(0,0,0,1)$ for multiplication.

\subsection{Edit and answer}

Algorithm 1 gives the procedure. It reads the target value, updates the target node, marks its descendants, re-executes the affected nodes in topological order, and reads the query's output node. The version of each re-executed node is incremented. The algorithm assumes that the edit changes a value, not the dependency graph; structural edits are outside this version. Fig.~2 shows the execution path.

\begin{figure}[H]
\centering
\begingroup\makeatletter\ifcsname Gread@transgrouptrue\endcsname\let\Gread@transgrouptrue\Gread@transgroupfalse\fi\makeatother
\includegraphics[width=\linewidth,height=.34\textheight,keepaspectratio]{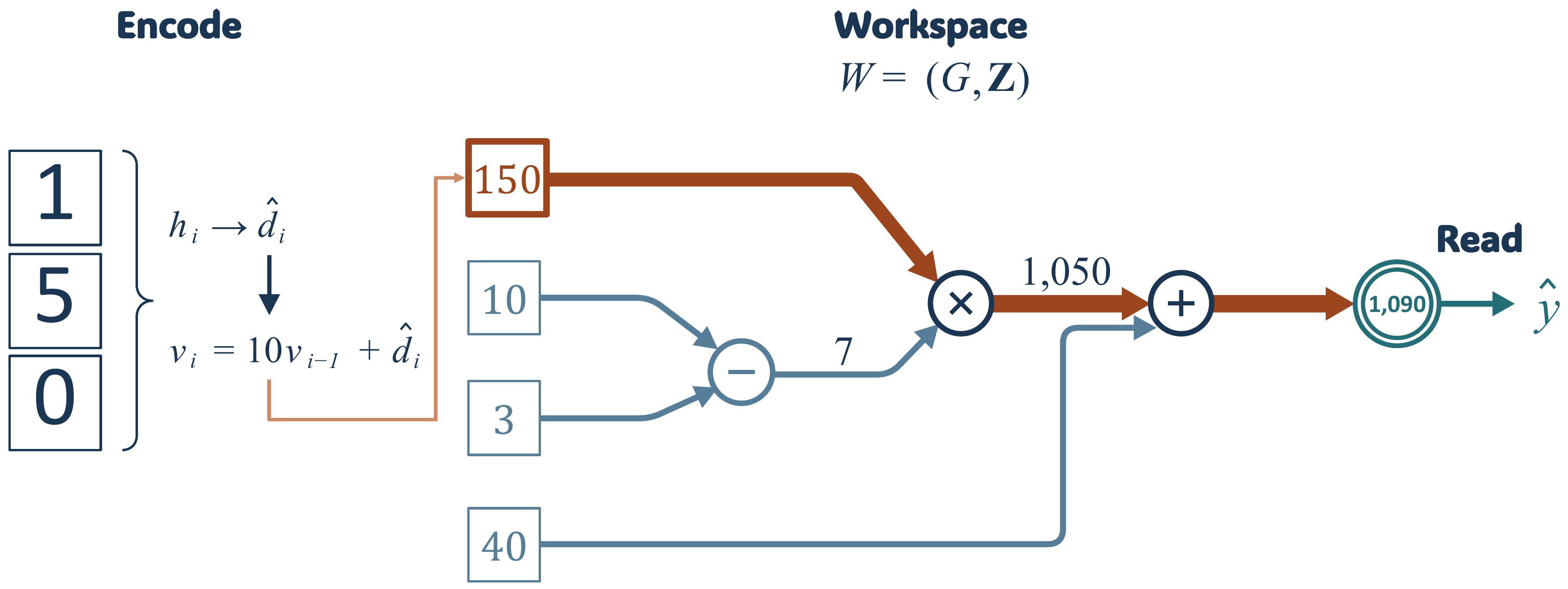}
\endgroup
\caption{Local re-execution after a unit-price edit. The digit readout and decimal recurrence encode 150. The updated price is multiplied by the stored quantity of 7, giving a goods cost of 1,050. Adding the shipping cost of 40 gives the revised total of 1,090. Orange marks the update path and blue lines carry reused values.}
\end{figure}

\begin{figure}[!t]
\begin{minipage}{\columnwidth}
{\fontseries{m}\fontfamily{lmtt}\renewcommand{\ttdefault}{lmtt}\fontsize{8}{9.6}\selectfont
\begin{verbatim}
Algorithm 1: EDIT_AND_ANSWER
Input: W=(G,Z), edit (target, op, value), query q
Output: answer y_hat, updated workspace W'

1  if target is not an input node then reject the edit
2  Z[target] <- parse(value)
   version[target] <- version[target] + 1
3  A <- Desc(target)
4  mark every node in A as stale
5  for each node j in topological order of G do
6      if j in A then
7          Z[j] <- execute(o_j, Z[Pa(j)], roles(j))
8          version[j] <- version[j] + 1
9          clear the stale flag of j
10 y_hat <- read(q, Z[Z_out(q)])
11 return y_hat, W'
\end{verbatim}
}
\end{minipage}
\end{figure}

\subsection{Language instantiations}

\textbf{Neural belief revision.} Each premise and each candidate conclusion is encoded independently by a frozen Qwen3-1.7B. Node projections, a four-layer continuous-state executor, and a shared candidate scoring head are trained on synthetic belief situations; a new premise is written into a third input slot and the prediction is read from the conclusion state. Training covers modus ponens and modus tollens over 16 scenario skeletons and holds out 4 skeletons. The external test uses the archived 641 Belief-R pairs.

\textbf{Procurement change instructions.} Each order has two revised quotes, one changing the unit price and one changing the shipping cost. The order and quotes are provided as structured data; the decision is a short English instruction. A parser reads the named field, the order, or the delivery comparison and selects the supplier; the amount is then recomputed from the selected quote. The instruction templates vary which supplier the parser must select.

\section{Experimental Setup}

\subsection{Branch graphs}

Branch graphs have 5, 7, or 12 branches. Inputs are integers in 0--9, 60--99, or 100--999. Mixed graphs apply add, subtract, and multiply at the first layer and add or subtract at the merge layers. The formal set contains 5,400 base tasks; each task receives one private-input edit and one shared-input edit, giving 10,800 edits. The same formal items are used for each of three fitting seeds (42, 43, 44); there is no test-set selection.

\subsection{Belief-R}

The 641 archived time\_t/time\_t1 pairs are used with the official logprob protocol. BU is computed on the 509 pairs whose ground-truth belief changes, BM on the 132 pairs whose belief should be maintained, and BREU=(BU+BM)/2. The neural instantiation is compared with copying its own initial answer, with a full rebuild, with the structured rule solver, and with the archived Qwen3-1.7B and Llama-3.2-1B baselines.

\subsection{Procurement}

There are 300 synthetic orders and 600 instructions, two per order, each pair of instructions flipping the manager's decision in opposite directions. Instructions are grouped by whether they name the supplier, the quote order, or the delivery comparison. Qwen3-1.7B selects the supplier directly; the parser selects from the instruction; the amount is recomputed from the selected quote.

\subsection{Metrics and controls}

Arithmetic is scored by exact whole-integer match. Edit accounting reports executed derived nodes, preserved nodes, route agreement, and wall-clock time on CPU. Belief-R reports BU, BM, BREU, and paired bootstrap intervals. Procurement reports single-instruction accuracy and paired-decision accuracy. Controls are a two-layer ReLU network trained on the same node samples and an exact symbolic executor with known formulas.

\subsection{Implementation}

The encoder is a frozen Qwen3-1.7B with a 256-dimensional projection. Calibration, place recursion, and operator coefficients are least-squares fits on CPU. Cached graph updates were timed on a CPU with six alternating local and rebuild measurements per edit. We report the median for each item. The uncached latency tests used four Intel Core i7-14650HX threads or an NVIDIA GeForce RTX 4060 Laptop GPU. The neural Belief-R experiments and the hotel language-model baselines ran on an NVIDIA GeForce RTX 5090. The hotel baselines used PyTorch 2.8.0 with CUDA 12.8 and Transformers 5.22.2. Graph construction, edit sets, and the formal items were frozen before the formal runs (\texttt{frozen.json} records the SHA-256 of the scripts and features).

\section{Results}

\subsection{Where the continuous state fails}

On the four-branch development set, the earlier continuous-state model reads inputs at 1,500/1,500 but the first derived layer at 1,033/1,200, the second at 226/600, and the root at 41/300; a separate final-answer read-out reaches 73/300. Replacing only the read-out with a ridge regression on the root representation raises development accuracy to 80.3\%, 80.3\%, and 42.7\% for 2, 4, and 8 branches, versus 59.7\%, 24.3\%, and 16.3\% for the original read-out. The deeper the graph, the less a read-out-only fix recovers. This localizes the failure to exact multi-layer numeric computation rather than to the graph or the edit operation. Fig.~3 summarizes the diagnosis and the design ablation.

\begin{figure}[H]
\centering
\includegraphics[width=\linewidth,height=.34\textheight,keepaspectratio]{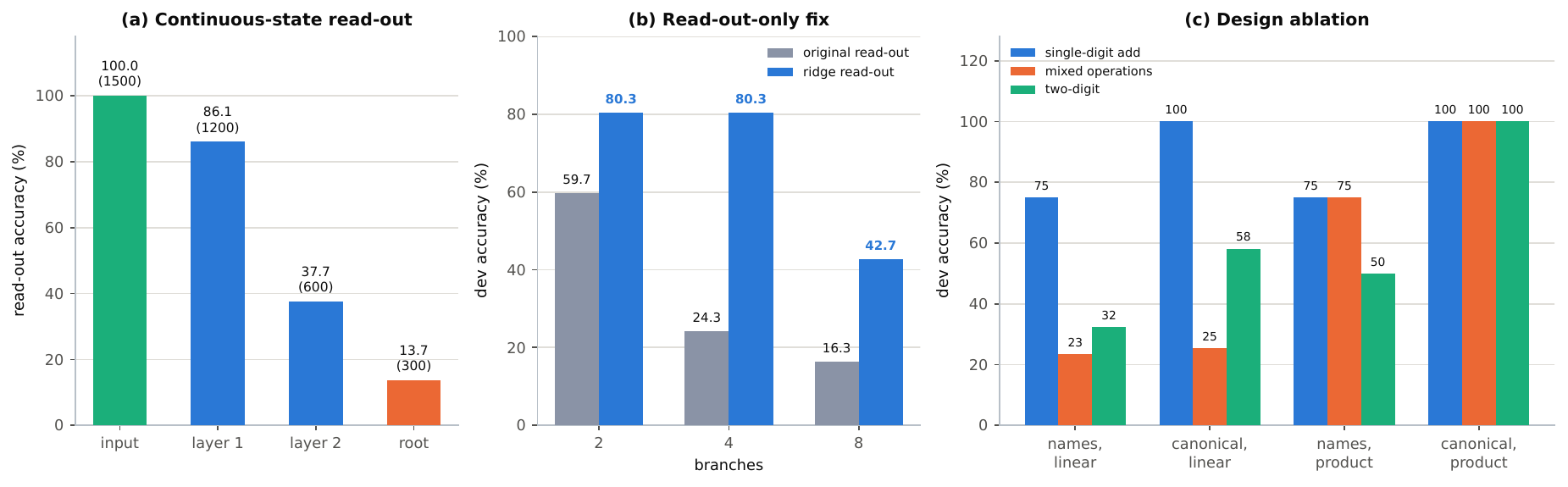}
\caption{Where the continuous state fails and what fixes it. (a) Layer-by-layer read-out accuracy of the previous continuous-state model on a four-branch graph. (b) Development accuracy of a read-out-only ridge regression versus the original read-out at 2, 4, and 8 branches. (c) Development ablation of canonical digit formatting and the product term.}
\end{figure}

\subsection{Two design choices that make the workspace exact}

Table 2 reports the development ablation. Canonical digit formatting raises single-digit addition from 720/960 to 960/960 and two-digit accuracy from 259/800 to 465/800, because a new variable name no longer changes the read-out. The product term raises mixed-operation accuracy from 244/960 to 960/960, because multiplication needs a bilinear term. With both choices, the development set answers 2,720/2,720 edits.

A separate ablation tests whether the encoder matters. Each condition replaces the 256-dimensional digit representation while keeping the ten digit labels, the place recursion, and the fitted operators. Qwen features, raw token embeddings, one-hot digits, and a fixed random Gaussian vector all answer 10,800/10,800 on the formal set. Across these four representations, the calibrated readout supplies the same digit values to the fitted operators.

\begin{table}[!t]
\centering
\caption{Development ablation of the two representation choices (edits answered / total).}
\footnotesize\setlength{\tabcolsep}{3pt}
\begin{tabularx}{\linewidth}{>{\hsize=1.45\hsize\raggedright\arraybackslash}X>{\hsize=0.77\hsize\centering\arraybackslash}X>{\hsize=0.77\hsize\centering\arraybackslash}Xc}
\toprule
Setting & Single-digit add & Mixed operations & Two-digit \\ \midrule
Variable names, linear terms & 720/960 & 225/960 & 259/800 \\
Canonical digits, linear terms & 960/960 & 244/960 & 465/800 \\
Variable names, with product & 720/960 & 720/960 & 400/800 \\
Canonical digits, with product & 960/960 & 960/960 & 800/800 \\ \bottomrule
\end{tabularx}
\end{table}

\subsection{Exact arithmetic after edits}

Table 3 and Fig.~4(a) report the formal runs. Across 5,400 base tasks and 10,800 edits, all three fitting seeds answer 10,800/10,800 exactly; local re-execution and full rebuild agree on 10,800/10,800; unaffected nodes are preserved in 10,800/10,800; and 5,400 private edits skip part of the graph while remaining correct. A two-layer ReLU network trained on the same node samples answers 1,452/10,800, and an exact symbolic executor answers 10,800/10,800. The prior continuous-state model on the same 2-, 4-, and 8-branch items answers 237/400, 85/400, and 61/400, versus 400/400 for the new workspace.

\begin{figure}[!htbp]
\centering
\includegraphics[width=\linewidth,height=.34\textheight,keepaspectratio]{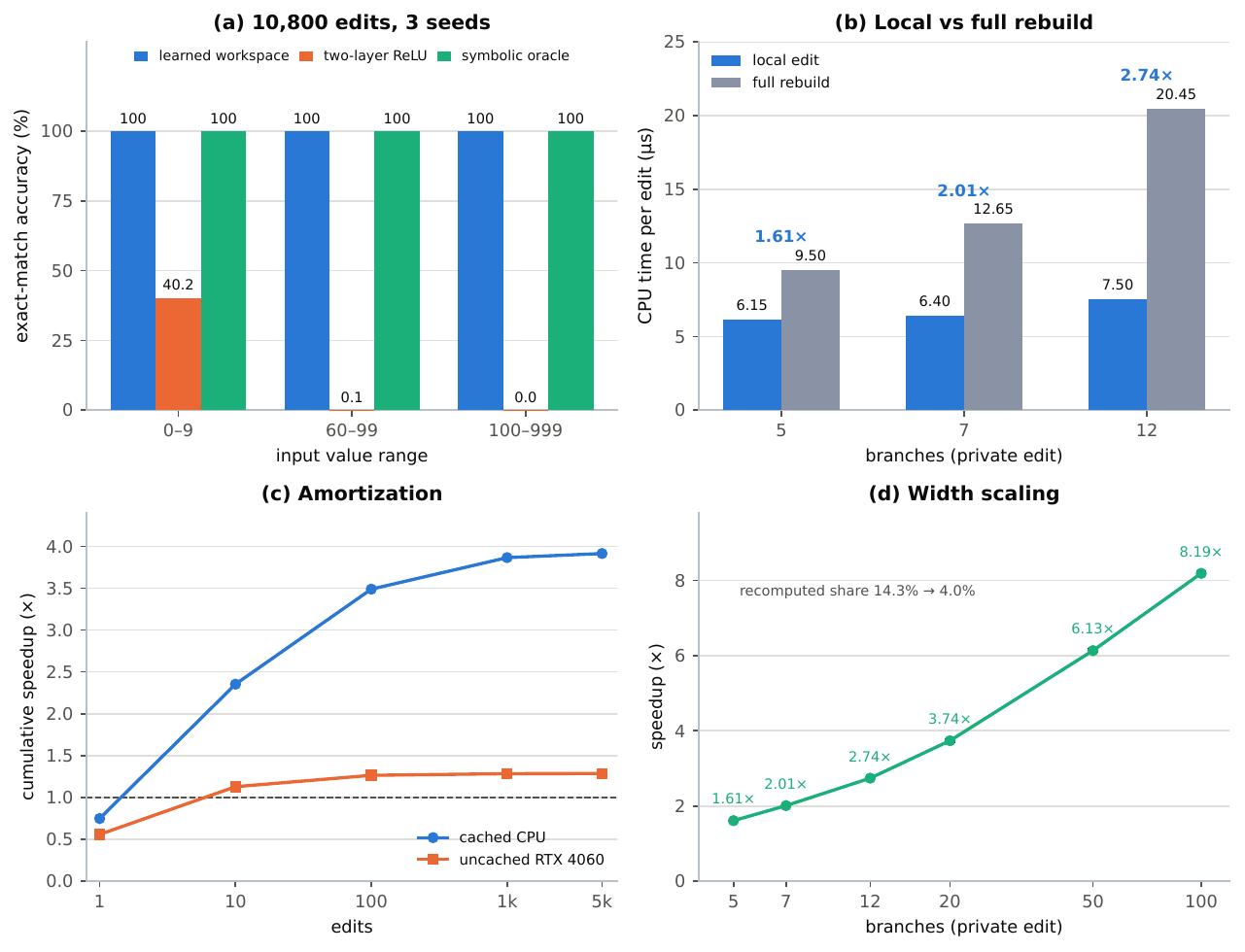}
\caption{Formal branch-graph results. (a) Exact-match accuracy of the new workspace, a two-layer ReLU control, and the symbolic executor across three value ranges. (b) CPU edit time for private edits at 5, 7, and 12 branches; private edits are faster than full rebuild. Shared edits affect the whole graph and do not speed up (Table 4). (c) Cumulative speedup over 5,000 edits with cached CPU features and uncached GPU encoding; break-even is the second and fifth edit, respectively. (d) Private-edit speedup at 5, 7, 12, 20, 50, and 100 branches; the recomputed share falls from 14.3\% at 20 branches to 4.0\% at 100 branches.}
\end{figure}

\begin{table}[!t]
\centering
\caption{Formal branch-graph evaluation (three fitting seeds; same formal items).}
\footnotesize\setlength{\tabcolsep}{3pt}
\begin{tabularx}{\linewidth}{lc>{\hsize=1.34\hsize\centering\arraybackslash}X>{\hsize=0.75\hsize\centering\arraybackslash}X>{\hsize=0.91\hsize\centering\arraybackslash}X}
\toprule
Input range & Edits & New workspace (each seed) & Two-layer ReLU & Symbolic executor \\ \midrule
0--9 & 3,600 & 3,600 & 1,448 & 3,600 \\
60--99 & 3,600 & 3,600 & 3 & 3,600 \\
100--999 & 3,600 & 3,600 & 1 & 3,600 \\
Total & 10,800 & 10,800 & 1,452 & 10,800 \\ \bottomrule
\end{tabularx}
\end{table}

Note: the symbolic executor is an oracle on these graphs; it receives the operator formulas, while the workspace learns the value representation and fits the coefficients. The ReLU network shares the input format and the node samples. The 2-, 4-, and 8-branch comparison uses 400 edits per width.

\subsection{Local re-execution is cheaper for private edits}

Table 4 and Fig.~4(b) report CPU timings. Private edits are 1.61$\times$, 2.01$\times$, and 2.74$\times$ faster than full rebuild at 5, 7, and 12 branches, at 6.15--7.50 µs per edit versus 9.50--20.45 µs for rebuild. At 12 branches, a private edit executes 4.66 of 23 derived nodes. Shared edits reach every branch, so the local route recomputes the entire graph (speedup 0.94--0.95$\times$). These figures cache the digit features and measure graph update. To locate the amortization point, we ran one 5,000-step private-edit sequence on a 12-branch graph and compared cumulative local cost against rebuilding at every step. With cached features on CPU, the local route is already cheaper by the second edit; with uncached encoding on an RTX 4060 Laptop GPU, it is cheaper by the fifth edit, and at 5,000 steps the two routes reach 3.91$\times$ and 1.29$\times$ cumulative speedup. Fig.~4(c) plots the cumulative speedup against the number of edits. The benefit also grows with graph width: on 20, 50, and 100 branches the private-edit speedup is 3.74$\times$, 6.13$\times$, and 8.19$\times$, while the recomputed share of derived nodes falls from 14.3\% to 4.0\%; Fig.~4(d) plots this scaling. A single edit with encoding costs 429.37 ms on CPU and 59.29 ms on GPU; the microsecond figures are therefore graph-update latencies, and the end-to-end amortization is the curve above.

\begin{table}[!t]
\centering
\caption{CPU edit timing (fit seed 42, 1,800 edits per cell). Times are medians in µs. Speedups use total times over the same edits.}
\footnotesize\setlength{\tabcolsep}{3pt}
\begin{tabularx}{\linewidth}{l>{\hsize=0.91\hsize\centering\arraybackslash}X>{\hsize=1.05\hsize\centering\arraybackslash}X>{\hsize=1.05\hsize\centering\arraybackslash}X>{\hsize=0.98\hsize\centering\arraybackslash}X}
\toprule
Branches & Local (private) & Rebuild (private) & Private speedup & Shared speedup \\ \midrule
5 & 6.15 & 9.50 & 1.61$\times$ & 0.95$\times$ \\
7 & 6.40 & 12.65 & 2.01$\times$ & 0.95$\times$ \\
12 & 7.50 & 20.45 & 2.74$\times$ & 0.94$\times$ \\ \bottomrule
\end{tabularx}
\end{table}

We divide total rebuild time by total local time to compute speedup. All predictions match the reference answers. Timing includes state copying, value encoding, node execution, and reading the final integer. The 12-branch private edit executes 4.66 of 23 derived nodes on average.

\subsection{Neural belief revision}

Table 5 and Fig.~5 report the Belief-R results. The neural workspace reaches BREU 0.362, above copying its own initial answer (0.314) and below the structured rule solver (0.506). It answers 110/509 update cases (21.6\%) versus 45/509 (8.8\%) for the rule solver, but maintains only 67/132 (50.8\%) versus 122/132 (92.4\%). The gain over copying is 0.047 (95\% bootstrap interval [0.013, 0.080]). Local re-execution and full rebuild agree on 641/641 pairs. A threshold-fused variant, which uses the neural answer only when the neural model changes the belief with confidence above a development-selected 0.95, answers 141/509 update and 99/132 maintenance cases for BREU 0.514; the paired gain over the rule solver is +0.0072 with a 95\% interval of [-0.0293, +0.0435], so fusion points in the right direction but is not statistically distinguishable from the rule solver. The decomposition shows why the effect is small: relative to the rule solver, fusion routes 128 items to the neural model, gains 96 update cases (45 to 141) but loses 23 maintenance cases (122 to 99), and the two roughly cancel; 23 of the 128 gated updates fall on items that should have been maintained. The archived Qwen3-1.7B and Llama-3.2-1B baselines reach BREU 0.203 and 0.016.

\begin{figure}[!t]
\centering
\includegraphics[width=\linewidth,height=.34\textheight,keepaspectratio]{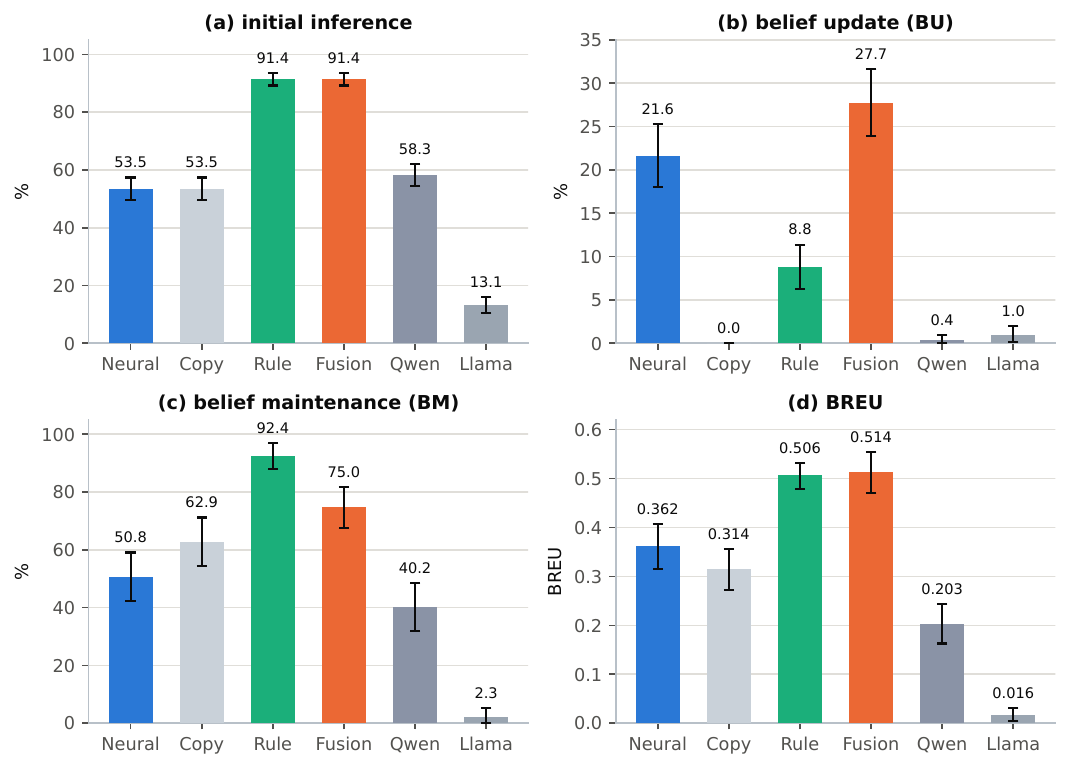}
\caption{Belief-R (641 pairs, official logprob protocol). (a) initial inference, (b) belief update, (c) belief maintenance, (d) BREU. Neural is the neural workspace, Copy reuses its initial answer, Rule is the structured rule solver, Fusion is confidence-gated fusion, and Qwen/Llama are zero-shot baselines. Fusion inherits the rule solver's initial answer. Error bars are 95\% bootstrap intervals; the neural workspace is a separate instantiation from the rule solver.}
\end{figure}

\begin{table}[!t]
\centering
\caption{Belief-R (641 pairs, official logprob protocol).}
\renewcommand{\arraystretch}{1.48}
\footnotesize\setlength{\tabcolsep}{3pt}
\begin{tabularx}{\linewidth}{>{\hsize=1.33\hsize\raggedright\arraybackslash}X>{\hsize=0.67\hsize\centering\arraybackslash}Xccc}
\toprule
Method & Initial correct & BU (509) & BM (132) & BREU \\ \midrule
Neural workspace, local update & 343 & 110 (21.6\%) & 67 (50.8\%) & 0.362 \\
Neural workspace, copy initial & 343 & 0 & 83 (62.9\%) & 0.314 \\
Structured rule solver & 586 & 45 (8.8\%) & 122 (92.4\%) & 0.506 \\
Neural workspace + rule fusion & 586 & 141 (27.7\%) & 99 (75.0\%) & 0.514 \\
Qwen3-1.7B zero-shot & 374 & 2 (0.4\%) & 53 (40.2\%) & 0.203 \\
Llama-3.2-1B zero-shot & 84 & 5 (1.0\%) & 3 (2.3\%) & 0.016 \\ \bottomrule
\end{tabularx}
\end{table}

\subsection{Procurement change instructions}

Table 6 reports the procurement results. Fig.~6 shows the zero-shot comparison by instruction type. Qwen3-1.7B selects the correct supplier in 396/600 instructions and satisfies both paired decisions in 99/300; six development demonstrations raise this to 443/600 and 148/300, while explicit parsing remains at 600/600 and 300/300. The gap is largest for delivery comparisons: zero-shot Qwen answers 101/200 single instructions but only 1/100 paired decisions, and six-shot Qwen answers 119/200 and 21/100, because it does not consistently apply the comparison in both directions.

\begin{figure}[!t]
\centering
\includegraphics[width=\linewidth,height=.34\textheight,keepaspectratio]{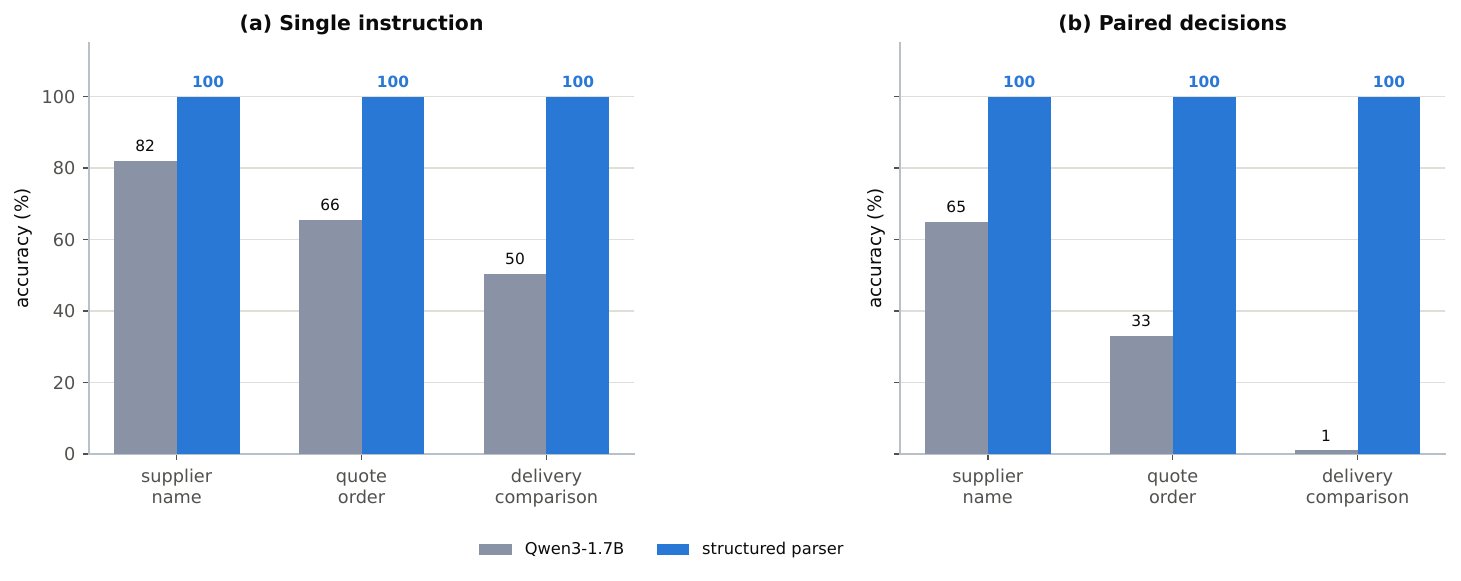}
\caption{Procurement change instructions. Zero-shot single-instruction accuracy and paired-decision accuracy for Qwen3-1.7B and the structured parser, by instruction type. The six-shot Qwen scores are in Table 6.}
\end{figure}

\begin{table}[!t]
\centering
\caption{Procurement change instructions (300 orders, 600 instructions, paired decisions).}
\footnotesize\setlength{\tabcolsep}{3pt}
\begin{tabularx}{\linewidth}{>{\hsize=1.18\hsize\raggedright\arraybackslash}X>{\hsize=0.99\hsize\centering\arraybackslash}X>{\hsize=0.99\hsize\centering\arraybackslash}X>{\hsize=1.12\hsize\centering\arraybackslash}X>{\hsize=1.12\hsize\centering\arraybackslash}X>{\hsize=0.81\hsize\centering\arraybackslash}X>{\hsize=0.81\hsize\centering\arraybackslash}X}
\toprule
Instruction type & Qwen zero single & Qwen zero paired & Qwen 6-shot single & Qwen 6-shot paired & Parser single & Parser paired \\ \midrule
Supplier name & 164/200 & 65/100 & 186/200 & 86/100 & 200/200 & 100/100 \\
Quote order & 131/200 & 33/100 & 138/200 & 41/100 & 200/200 & 100/100 \\
Delivery comparison & 101/200 & 1/100 & 119/200 & 21/100 & 200/200 & 100/100 \\
Total & 396/600 & 99/300 & 443/600 & 148/300 & 600/600 & 300/300 \\ \bottomrule
\end{tabularx}
\end{table}

Note: paired decisions flip the manager's decision on the same order; both must be answered correctly. Six demonstrations are drawn from the development set and cover each decision type. The parser is a controlled structured diagnostic, and the fallback rule never triggered on the formal set. Fig.~6 plots the zero-shot single-instruction and paired-decision accuracies by instruction type.

\subsection{Does the workspace read values or names?}

A node-typed workspace is only editable if a value can be addressed by its variable rather than by its position. We separate the two layers with a set of surface-form tests. Replacing every variable name with a held-out name preserves all 10,800 answers: the calibrator generalizes from the digit representation, not from the observed names. Bypassing the name normalization step drops the count to 47 correct answers, which shows that the normalization is doing real work: raw strings must be canonicalized before the digit interface can read them. Encoding an unseen sentence format or English digit words without an adapter gives 65 and 129 correct answers, and an explicit sentence adapter or a digit dictionary restores all 10,800 in each case. Changing the padding batch during feature extraction gives 10,470 (a different batch size and sequence layout; reordering inputs under dynamic padding gives 9,847, Section~VIII). With a fixed 8$\times$96 shape, all 170 digit vectors are identical under reordering, and recalibration at that shape restores 10,800/10,800 for both orders. A learning curve shows how far the raw-text readout can be pushed: with 10, 30, or 100 training examples per digit, held-out names reach 8.9\%, 3.6\%, and 19.7\%; adding unseen sentence forms gives 5.7\%, 1.6\%, and 6.8\%; adding English digit words gives 2.1\%, 1.8\%, and 12.9\%. None of the three budgets reaches 95\%, while an explicit format and digit-word adapter reaches 100\% at the lowest budget (10 examples per digit). Fig.~7 plots the three curves against the adapter. The adapter uses a full-string grammar and an English-digit dictionary to map each supported form to \texttt{s = d}. Section~VI-I tests field identification in hotel dialogue.

\begin{figure}[!t]
\centering
\includegraphics[width=\linewidth,height=.34\textheight,keepaspectratio]{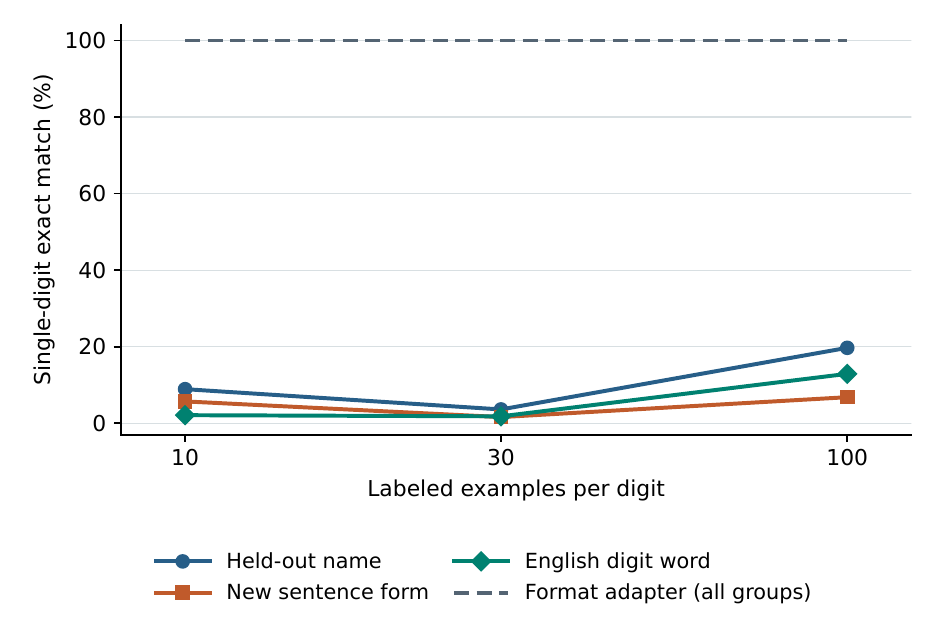}
\caption{Learning the text-to-value interface. Exact-match readout on 1,000 held-out strings as a function of labeled examples per digit, for held-out names, unseen sentence forms, and English digit words. The dashed line is the explicit format and digit-word adapter, which reaches 100\% at ten examples per digit.}
\end{figure}

\subsection{Composition, repetition, and encoder transfer}

Table 7 summarizes composition, repetition, and encoder transfer. A reusable workspace must survive combinations and long edit sequences. Both orders of two private edits, and both orders of a private and a shared edit, agree on every graph; the five composition paths cover 18,000 steps, and every step preserves unaffected nodes and agrees with a rebuild. Over 500 twenty-edit trajectories, all 10,000 intermediate answers are exact; the mean cumulative number of executed derived nodes grows from 42.09 at step 5 to 95.10 at step 10 and 190.23 at step 20, so repeated editing costs linear work in the number of edits and does not degrade accuracy. Replacing the Qwen encoder with a frozen Llama-3.2-1B-Instruct adapter, refitting the digit readout and arithmetic coefficients, keeps all 10,800 edits exact. Three new data seeds, each with 10,800 edits, also stay at 100\% accuracy, preservation and agreement, with zero between-seed standard deviation; the exact 10,800/10,800 result corresponds to a 95\% Clopper--Pearson lower bound of 99.97\%, which is the appropriate summary for a finite sample. Composition, repetition, and encoder identity are therefore not where the workspace fails.

\begin{table}[!t]
\centering
\caption{Composition, repetition, and encoder transfer.}
\footnotesize\setlength{\tabcolsep}{3pt}
\begin{tabularx}{\linewidth}{>{\hsize=1.74\hsize\raggedright\arraybackslash}X>{\hsize=0.70\hsize\centering\arraybackslash}X>{\hsize=0.60\hsize\centering\arraybackslash}X}
\toprule
Condition & Sample & Exact answers \\ \midrule
Two private inputs, A then B or B then A & 2,000 per order & 2,000 each \\
Private and shared input, either order & 2,000 per order & 2,000 each \\
Shared input alone & 2,000 & 2,000 \\
Steps 5, 10 and 20 of a trajectory & 500 per position & 500 each \\
Llama-3.2-1B-Instruct encoder & 10,800 edits & 10,800 \\
Three new data seeds & 10,800 each & 10,800 each \\ \bottomrule
\end{tabularx}
\end{table}

\subsection{Hotel bills from independent utterances}

The procurement study supplies structured fields; the open question is whether the system can find the field to change in real language. We draw 65 guest utterances and their preceding clerk turns from 48 dialogues of the official MultiWOZ 2.2 test set \cite{zang2020multiwoz} and construct bills for 24 bookings, eight each at lengths three, four, and five. Each pair shares a prefix and ends in opposing changes. Systems receive the dialogue text and the initial bill. A fixed parser selects either the guest count or the number of nights and extracts its value; the workspace then applies the edit and re-executes the bill. Table 8 reports the results.

\begin{table}[!t]
\centering
\caption{Hotel bill updates over 48 trajectories (192 steps).}
\footnotesize\setlength{\tabcolsep}{3pt}
\begin{tabularx}{\linewidth}{>{\hsize=1.68\hsize\raggedright\arraybackslash}Xc>{\hsize=0.79\hsize\centering\arraybackslash}X>{\hsize=0.79\hsize\centering\arraybackslash}X>{\hsize=0.74\hsize\centering\arraybackslash}X}
\toprule
System & Exact steps & All steps exact & Exact last step & Median ms/step \\ \midrule
Learned local update & 163/192 & 34/48 & 41/48 & 0.0108 \\
Symbolic local update & 163/192 & 34/48 & 41/48 & 0.0055 \\
Learned full rebuild & 163/192 & 34/48 & 41/48 & 0.0152 \\
Qwen3-1.7B direct & 0/192 & 0/48 & 0/48 & 948.15 \\
Qwen3-1.7B, 4-shot CoT & 147/192 & 16/48 & 31/48 & --- \\
Qwen3-1.7B front-end + workspace & 158/192 & 29/48 & 34/48 & --- \\
Qwen3-8B direct & 0/192 & 0/48 & 0/48 & --- \\
Qwen3-8B CoT, format-audited & 164/192 & 28/48 & 37/48 & --- \\ \bottomrule
\end{tabularx}
\par\smallskip\begin{minipage}{\linewidth}\footnotesize\raggedright CoT = explicit reasoning with final-line extraction; a dash indicates that timing was not collected for that condition.\end{minipage}
\end{table}

The 8B CoT preset score is 71/192 with 79 parsed; the format audit applies one rule identically to all models---read the final nonempty line, strip a Markdown heading, accept the fixed amount label---and never selects by truth; eight 8B outputs reached the generation limit. The rule parser identified the field in 177/192 steps and 62/65 utterances; the 1.7B front-end identified the field in 188/192 and both field and value in 170/192. The three parser-based systems returned identical bills, both final bills were exact in 19/24 pairs, and 15 incorrect bills coincided with a field-identification failure while 14 inherited an earlier error. Parseability controls: constrained decoding makes all 192 1.7B direct outputs scorable integers and none matches the bill; four demonstrations also make every output scorable while the amount remains wrong on every step; the 8B direct run parses 190/192 outputs and answers none. McNemar on 48 paired trajectories: 1.7B front-end + workspace versus 1.7B 4-shot CoT p=0.007 (paired +27.1 points, 95\% interval +6.25 to +45.83); versus 8B CoT p=1.0.

Three results follow. First, the learned workspace and the symbolic executor produce identical bills, step for step. Local updates and full rebuilds differ only in latency. Second, the residual errors are attributable: 15 of the 29 incorrect steps start with a field-identification failure, and 14 inherit an earlier error. The 1.7B front-end recognizes the field in 188/192 steps and both field and value in 170/192; with the workspace it reaches 158/192, 29/48 all-step, and 34/48 final. Third, stronger language baselines close the single-step gap. Four-shot 1.7B chain-of-thought reaches 147/192 and 16/48 all-step; zero-shot 1.7B CoT reaches only 29/192. An 8B chain-of-thought model reaches 71/192 under the preset score; one format-normalization rule applied identically to all models---read the final nonempty line, strip a Markdown heading, and accept the fixed amount label---raises its parsed outputs to 184/192 and its score to 164/192, with 28/48 all-step and 37/48 final. Against the rule front-end (163/192, 34/48, 41/48), the paired difference is +0.52 percentage points for steps (95\% interval -9.38 to +10.42) and -12.5 points for full trajectories (-33.33 to +6.25); neither is significant. The 1.7B front-end also improves full trajectories over 1.7B 4-shot CoT from 16/48 to 29/48 (McNemar p=0.007; paired difference +27.1 points, 95\% interval +6.25 to +45.83) and is statistically indistinguishable from 8B CoT (29/48 versus 28/48; p=1.0); its single-step accuracy is lower (158/192 versus 164/192). The hotel replay pairs utterances from MultiWOZ with bills and paired edits constructed for this evaluation.

\subsection{Reuse, device latency, and additional operators}

Three further measurements bound the engineering picture; Table 9 reports single-edit latency including uncached encoding. Reading two branch nodes and the root from one workspace takes 214.23 ms, against 599.79 ms when each query rebuilds, a 2.80$\times$ saving with all 16,200 answers correct; the reuse benefit therefore extends from edits to queries. Including uncached encoding, a private edit takes 429.37 ms on CPU and 59.29 ms on an RTX 4060 Laptop GPU; a shared edit takes 423.46 ms and 60.61 ms. The original GPU shared-edit run had 34/36 exact; the two errors start in input digit readout and are amplified by multiplication across the rounding threshold. With a fixed 8$\times$96 batch and recalibration at the matching precision, FP32, FP16, and BF16 each answer 36/36. This locates the remaining device-side cost in encoding rather than in graph update. Extending the operator set to a graph with two quotients feeding a comparison is less clean. The original shared-basis fit yields 7,414/10,800 exact roots, against 10,800/10,800 for rational arithmetic, and 3,369 of the 3,386 root failures start at a node that uses a spurious fitted quotient term in an addition or subtraction. The cause is the shared basis: every operator is fitted on the same seven terms (1, l, r, l·r, l/r, gt, lt), so addition and subtraction nodes can carry a small division coefficient. A ridge fit on the same basis, with $\alpha$ chosen on 1,080 development edits, raises the count to 9,603/10,800 (89\%); a strict per-operator mask that removes the comparison indicator from comparisons falls to 3,076/10,800, because a linear readout of a comparison is a poor fit. Ridge regularization reduces errors from the shared basis. With the comparison indicator removed, the linear readout struggles to order the two quotient values.

\begin{table}[!t]
\centering
\caption{Single-edit latency including uncached encoding.}
\footnotesize\setlength{\tabcolsep}{3pt}
\begin{tabularx}{\linewidth}{lc>{\hsize=1.00\hsize\centering\arraybackslash}X>{\hsize=1.00\hsize\centering\arraybackslash}Xcc}
\toprule
Input edited & Edits & CPU median (ms) & GPU median (ms) & CPU exact & GPU exact \\ \midrule
Private & 36 & 429.37 & 59.29 & 36/36 & 36/36 \\
Shared (original) & 36 & 423.46 & 60.61 & 36/36 & 34/36 \\
Shared (recalibrated GPU) & 36 & --- & --- & --- & 36/36 \\ \bottomrule
\end{tabularx}
\par\smallskip\begin{minipage}{\linewidth}\footnotesize\raggedright Timing starts from an existing workspace with a known edit target and includes tokenization, encoder execution, transfers, graph update, and integer readout. Each paired item was timed once after warm-up, using four i7-14650HX threads or an RTX 4060 Laptop GPU. The original GPU run used dynamic shapes. Recalibration used a fixed $8\times96$ batch at the evaluated precision on the same 36 shared edits. No paired latency was recorded for that run.\end{minipage}
\end{table}

\section{Discussion}

\subsection{Why the explicit workspace computes exactly}

The continuous-state version failed because a $2\times256$ vector did not carry exact multi-digit numbers through multiple layers; a layer-by-layer probe showed the error appearing at the first derived layer. The explicit workspace removes that failure mode by construction: a value is a number, a digit is represented in a canonical format, place value is a fitted recursion, and an operator is a fitted function of its inputs. The network is used for representation, not for arithmetic. This is also why the ReLU control fails: an end-to-end network trained on the same nodes answers 1,452/10,800, while the structured representation answers all 10,800.

The task supplies the graph and labels each operator. The model learns the value representation and fits the operator coefficients to reference node values. At inference time, the graph determines which nodes an edit reaches.

\subsection{When local re-execution pays}

Local re-execution is faster exactly when the edit affects a small part of the graph. Private edits at 12 branches recompute 4.66 of 23 derived nodes and are 2.74$\times$ faster; shared edits affect all nodes and are slightly slower than rebuild (0.94$\times$), because the local path pays the accounting overhead without skipping work. This is a more precise statement than the earlier "no speedup" result, which came from a neural reader that dominated the edit time. The amortization is faster than a per-edit comparison suggests: on a 12-branch graph the cumulative local cost falls below repeated rebuild by the second edit with cached features and by the fifth with uncached GPU encoding, and at 5,000 steps the cumulative speedups are 3.91$\times$ and 1.29$\times$. The benefit also grows with graph width: 3.74$\times$ at 20 branches, 6.13$\times$ at 50, and 8.19$\times$ at 100, with the recomputed share of derived nodes falling from 14.3\% to 4.0\%. The saving per edit is small in absolute terms, but it compounds while the initial build is amortized.

\subsection{Update versus maintenance in belief revision}

The rule solver maintains a belief when the new premise is irrelevant (122/132) but almost never updates it (45/509). The neural workspace updates more often (110/509), but it maintains only 67/132, which is below copying the initial answer (83/132): the model is biased toward changing the belief, including cases where it should stay. Neither is close to solving belief revision, because deciding whether a new premise supplies a causal alternative is a pragmatic judgment that the synthetic training only partially covers. A natural response is to combine them: keep the rule solver for maintenance and accept a neural answer only when it changes the belief with high confidence. The fused variant scores 0.514 BREU and the rule solver scores 0.506. The paired interval for their difference includes zero.

\subsection{Representation versus addressing}

In the hotel replay, an error in selecting the field can carry over to later bills. In our runs the learned and symbolic workspaces produce identical bills, and every remaining error is traceable to the parser: 15 incorrect steps begin with a field-identification failure and 14 inherit an earlier error. The 1.7B direct model fails at both addressing and computation. A 1.7B front-end that identifies only the field and value, followed by the workspace, reaches 158/192 and leaves residual errors at the field boundary; it raises full trajectories from 16/48 for 1.7B 4-shot CoT to 29/48 (p=0.007) and matches an 8B chain-of-thought model (28/48, p=1.0), which reaches 164/192 on single steps. The procurement experiment shows the same split in a cleaner setting: Qwen answers 396/600 single instructions and only 99/300 paired decisions (443/600 and 148/300 with six demonstrations), while explicit parsing answers both at 100\%.

\subsection{Relation to the symbolic executor}

The symbolic executor uses the supplied formulas. InterLat fits coefficients to node values and recovers the same formulas for addition, subtraction, and multiplication. Both executors answer every edit on the primary arithmetic graphs correctly. InterLat names each editable input and records its descendants. For a private edit, widening the graph increases the number of branches that can keep their cached values, which accounts for the growing speedup over rebuilding. In the hotel task, both executors produce the same bill for a given field update. A wrong field selection can therefore persist even when every subsequent arithmetic operation is exact.

\section{Limitations}

The arithmetic layer is representation-agnostic: Qwen features, raw token embeddings, one-hot digits, and a fixed random vector all answer 10,800/10,800. The choice of input format matters for digit identification. With 100 labeled examples per digit, the raw-text readout reaches 19.7\% on held-out names, 6.8\% on new sentence forms, and 12.9\% on English digit words. The explicit adapter reaches 100\% on all three.

The arithmetic graphs supply operator identities and node labels during fitting, and the primary evaluation covers add, subtract, and multiply over 0--999. The quotient/comparison extension remains open: a shared-basis ridge fit reaches 9,603/10,800 (89\%), and a strict per-operator mask falls to 3,076/10,800 because a linear readout of a comparison is a poor fit.

The symbolic executor answers every arithmetic item exactly. The learned workspace's advantage is not exactness against the oracle but the editable structure and the local re-execution; on a task where the formulas are known, the symbolic executor is the simpler choice.

Surface form matters at the text boundary. Held-out variable names preserve all answers, but bypassing normalization drops the count to 47. Dynamic padding changes the encoder's features: only 60 of 170 digit vectors are identical under reordering, and reordered batches give 9,847/10,800. With a fixed 8$\times$96 shape the 170 vectors are identical under reordering, and recalibration at that shape restores 10,800/10,800 for both orders. A fixed shape and matching calibration are therefore required; dynamic shapes remain sensitive.

The neural Belief-R instantiation is below the rule solver in BREU (0.362 versus 0.506) and in maintenance (67/132 versus 122/132), and the threshold-fused variant reaches 0.514 with a paired interval that includes zero. The synthetic training covers 16 scenario skeletons with 4 held out, and open-domain belief revision is not tested.

The procurement task uses a small controlled template set. The hotel replay uses independent human utterances, but it is restricted to two mutable fields, and its billing rules and paired edit sequences were constructed for this evaluation rather than taken from an existing benchmark. Coupling a Qwen3-1.7B field-extraction front-end to the workspace raises full trajectories from 16/48 (1.7B 4-shot CoT) to 29/48 (McNemar p=0.007), matching an 8B CoT baseline (28/48, p=1.0) while single-step accuracy is lower (158/192 versus 164/192); the workspace with a rule front-end remains at 163/192 and 34/48. On complete trajectories, the rule front-end solves 34/48 and the 8B chain-of-thought model solves 28/48 (paired p=0.263). Six procurement demonstrations raise Qwen to 443/600 single and 148/300 paired, still below the parser.

The amortization and width-scaling figures cache the digit features; the uncached end-to-end cost is reported separately (429.37 ms on CPU, 59.29 ms on GPU per edit), and the cumulative crossovers refer to a single 12-branch sequence. Absolute milliseconds are not portable across hardware.

The workspace depends on node truth for fitting the operator coefficients. Extending the method to tasks without a symbolic reference would require another source of node-level supervision.

\section{Conclusion}

InterLat represents reasoning as a node-typed workspace with an explicit value at each node, a dependency graph that fixes variable identity and computation order, and an edit operation that re-executes only the descendants of an edited node. The arithmetic layer is representation-agnostic: once a linear readout maps ten digit labels to values, Qwen features, raw token embeddings, one-hot digits, and a fixed random vector all compute exactly. Across 5,400 branch graphs the 10,800 edits are exact for three fitting seeds, both edit orders, and 500 twenty-edit trajectories; a Llama encoder and three data seeds reproduce the result. Local execution is exact and increasingly cheaper with width: 3.74$\times$ at 20 branches, 6.13$\times$ at 50, and 8.19$\times$ at 100, and the cumulative local route beats repeated rebuild after the second edit with cached features and the fifth with uncached GPU encoding. On Belief-R a neural instantiation reaches BREU 0.362, and a threshold-fused variant reaches 0.514 with a paired interval that includes zero. On hotel bills driven by independent MultiWOZ utterances, learned and symbolic workspaces return identical bills and 34/48 trajectories are exact with the rule front-end; coupling a 1.7B field-extraction front-end to the workspace raises full trajectories from 16/48 (1.7B 4-shot CoT) to 29/48 (p=0.007) and matches an 8B CoT baseline (28/48), although single-step accuracy is lower; residual errors are in field identification.

The next step follows from the limitations. The workspace computes correctly when a field is identified, so the open problem is the interface from open language to a typed edit; the learned interface is weak with few examples, and an explicit adapter is currently required. The quotient/comparison extension needs a readout that is not linear in the two inputs. A learned field-identification front end and a non-linear comparison readout are the two directions that would extend the workspace beyond the reliability region characterized here.

\section*{Code and Data Availability}

The language experiments use the public Belief-R and MultiWOZ~2.2 datasets. Supplementary Data S1 contains the paired CPU timings for Table~4. The InterLat code, evaluation scripts, and arithmetic inputs are available at\\
\mbox{\url{https://anonymous.4open.science/r/interlat-BCBE/}}.

\section*{Conflict of Interest}

The authors declare no conflicts of interest.

\section*{Acknowledgment}

The authors used OpenAI Codex to assist with the experiments in Section~VI and Claude to review the manuscript before submission. No human subjects were involved.

\appendix

\section{Implementation details}

Each canonical string uses the same role marker. The ten digit vectors feed one fitted readout. Examples 10--39 calibrate the place recursion. Each primary operator fits four coefficients for a constant, two arguments and their product. Node supervision comes from 300 training graphs.

The formal branch graphs have 5, 7, or 12 branches and input ranges 0--9, 60--99, or 100--999. Mixed graphs apply add, subtract, and multiply at the first layer and add or subtract at the merge layers. The 5,400 base tasks each receive one private edit and one shared edit, giving 10,800 edits. The three fitting seeds use the same formal items; graph construction, edit sets, and formal items were frozen before the formal runs, and \texttt{frozen.json} records the SHA-256 of the scripts and features.

Edit timing is measured on CPU with six alternated repeats per edit and a per-item median before aggregation; speedup is the total rebuild time divided by the total local time for the same edits. Belief-R uses the official logprob protocol, with BU and BM computed on 509 and 132 pairs; paired bootstrap intervals resample pairs. The procurement orders, quotes, and instructions are provided as structured data, and each paired instruction flips the decision on the same order.

\section{Belief-R and procurement instantiations}

The neural Belief-R instantiation encodes each premise and candidate conclusion independently and trains node projections, a four-layer continuous-state executor, and a shared candidate scoring head. A new premise is written into a third input slot, and the prediction is read from the conclusion state. Training covers modus ponens and modus tollens over 16 scenario skeletons with 4 held out. The external test uses the 641 archived pairs, and the initial and final predictions are recorded for every pair.

The procurement parser reads the named field, the quote order, or the delivery comparison from the instruction, selects the supplier, and recomputes the amount from the selected quote. The formal set changes suppliers, orders, and sentence patterns, with two in-project formal templates per type and two opposite decisions per order; the fallback rule never triggered on the formal set. This is a controlled language diagnostic, and open-ended instructions need an independent source.

\apptocmd{\thebibliography}{\interlinepenalty=10000\relax}{}{}

\end{document}